\documentclass[sigconf]{acmart}

\AtBeginDocument{%
  }

\usepackage[utf8]{inputenc}
\usepackage[T1]{fontenc}
\usepackage[most,skins,theorems]{tcolorbox}
\usepackage{fancyvrb}
\usepackage{fvextra}
\usepackage{makecell}
\usepackage{multirow}
\usepackage{threeparttable}
\usepackage{array}
\usepackage{xcolor}
\usepackage{booktabs}
\usepackage{placeins}

\copyrightyear{2027}
\acmYear{2027}
\setcopyright{cc}
\setcctype{by}
\acmConference[KDD '27]{Proceedings of the 33rd ACM SIGKDD Conference on Knowledge Discovery and Data Mining V.1}{August 01--05, 2027}{San Jose, CA, USA}
\acmBooktitle{Proceedings of the 33rd ACM SIGKDD Conference on Knowledge Discovery and Data Mining V.1 (KDD '27), August 01--05, 2027, San Jose, CA, USA}
\acmDOI{10.1145/3862868.3871687}
\acmISBN{979-8-4007-3134-1/2027/08}

\definecolor{chatgptcolor}{HTML}{51A288}

\tcbset{
  promptbox/.style={
    width=\linewidth,
    top=7pt,
    bottom=2pt,
    colback=chatgptcolor!20!white,
    colframe=black,
    colbacktitle=black,
    enhanced,
    breakable,
    center,
    attach boxed title to top left={
      yshift=-0.1in,
      xshift=0.1in
    },
    boxed title style={
      boxrule=0pt,
      colframe=white,
    },
    fontupper=\ttfamily\small
  }
}
\newtcolorbox{Promptbox}[2][]{promptbox,title=#2,#1}

\begin{document}

\title{VeriMA: Memory-Enhanced LLM Agents for Verilog Code Generation}

\author{Yuxin Zhao}
\affiliation{%
  \institution{School of Computing and Information Systems, Singapore Management University}
  \country{Singapore}}
\email{yuxinzhao@smu.edu.sg}

\author{Zhiqin Zhang}
\affiliation{%
  \institution{School of Computing and Information Systems, Singapore Management University}
  \country{Singapore}}
\email{zhiqinzhang@smu.edu.sg}

\author{Ni Zhang}
\affiliation{%
  \institution{School of Computing and Information Systems, Singapore Management University}
  \country{Singapore}
  }
\email{ni.zhang.2025@phdcs.smu.edu.sg}

\author{Jinhai Hu}
\affiliation{%
  \institution{Institute of Microelectronics, A*STAR}
  \country{Singapore}}
\email{hujh@ime.a-star.edu.sg}

\author{Zhuoyi Lin}
\affiliation{%
  \institution{Institute of Advanced Intelligence and Computing, A*STAR}
  \country{Singapore}}
\email{Lin\_Zhuoyi@a-star.edu.sg}

\author{Zhiguang Cao}
\affiliation{%
  \institution{School of Computing and Information Systems, Singapore Management University}
  \country{Singapore}
  }
\email{zgcao@smu.edu.sg}

\begin{abstract}

LLM-based Verilog code generation has shown promise in reducing manual hardware design effort, but current agent-based systems still struggle with complex Register-Transfer Level (RTL) tasks. Simulation feedback is often routed as raw failure information, repairs are weakly grounded in signal behavior, and iterative debugging can revisit ineffective edits. We propose VeriMA, a memory-enhanced multi-agent framework for RTL generation built around route-aware context orchestration, structured evidence feedback, and scope-aware memory. VeriMA routes retrieved candidates, design knowledge, verification results, waveform traces, and previous attempts across the staged agentic workflow. It converts waveform mismatches into semantic evidence for targeted repair and separates loop-local, task-local, and cross-task memory to reduce repetitive ineffective repairs. Experiments show that VeriMA surpasses current methods, achieving a 99.4\% syntax pass rate and 97.4\% functional pass rate on VerilogEval v2, as well as a 96.0\% syntax pass rate and 88.0\% functional pass rate on RTLLM v2. We further organize VeriMA as a reusable toolkit that connects the core generation, refinement, waveform-debugging, and memory modules with benchmark-specific loading and evaluation interfaces, enabling evaluation on more realistic RealBench tasks.
\end{abstract}


\renewcommand{\shortauthors}{Yuxin Zhao et al.}


\maketitle

\section{Introduction}

\begin{figure}[t]
  \centering
  \includegraphics[width=\linewidth]{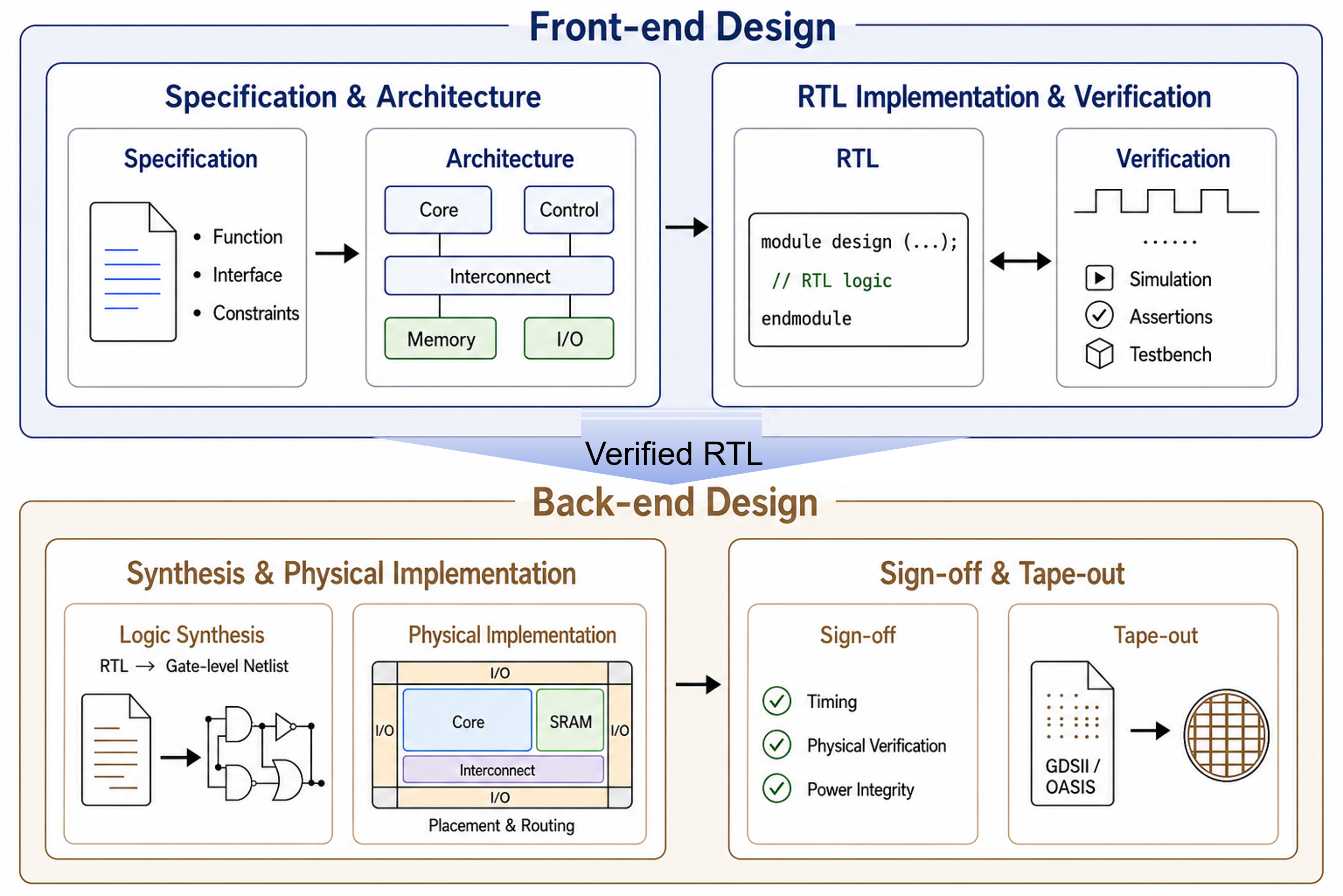}
  \caption{Overview of the modern digital hardware design pipeline. VeriMA targets automatic RTL generation from natural language specifications within the front-end design stage, before downstream synthesis and physical design.}
  \Description{A block diagram of the digital hardware design pipeline, highlighting RTL generation from natural language specifications in the front-end design stage.}
  \label{fig:chip_design_flow}
\end{figure}

Register-Transfer Level (RTL) design serves as a critical intermediate stage in the modern digital chip design pipeline, bridging high-level functional specifications and downstream hardware synthesis and verification processes, as illustrated in Figure~\ref{fig:chip_design_flow}. In practice, RTL implementations are typically written in hardware description languages (HDLs) such as Verilog. However, manually writing and debugging RTL code remains time-consuming and error-prone, creating a major bottleneck in the modern hardware development. Recent years have seen growing interest in using Large Language Models (LLMs) to generate Verilog code from natural-language descriptions, with standardized benchmarks such as VerilogEval \citep{liu2023verilogeval}, VerilogEval v2 \citep{pinckney2025revisiting}, and RTLLM v2 \citep{liu2024openllm} providing common testbeds for evaluating this capability. 

\begin{figure}[t]
  \centering
  \includegraphics[width=\linewidth]{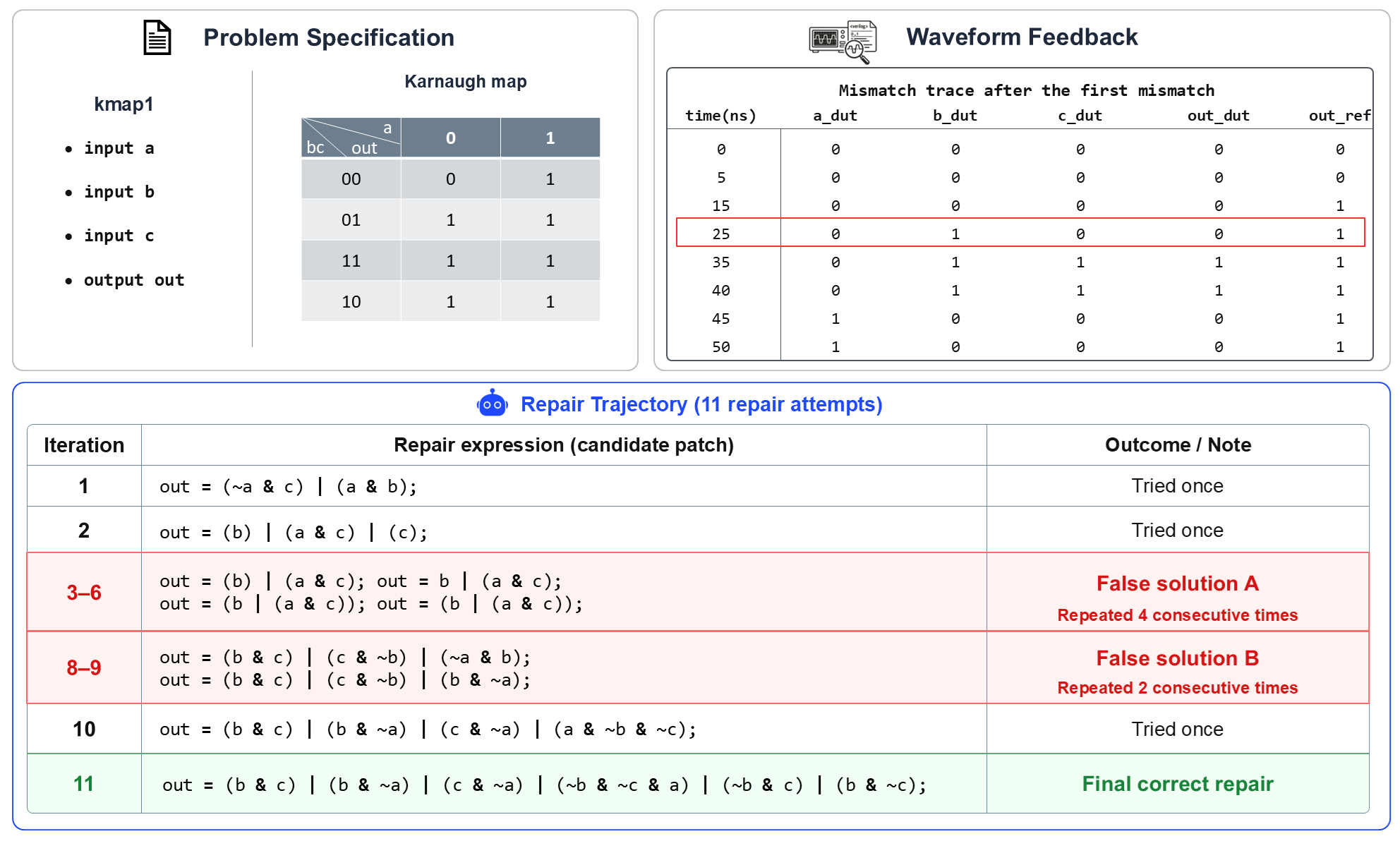}
  \caption{Failure case without scope-aware memory on \texttt{kmap1}. Under similar waveform feedback, the agent repeatedly revisits two ineffective repairs, applying each up to four times.}
  \Description{A repair-loop example showing repeated ineffective fixes for the kmap1 task under similar waveform feedback.}
  \label{fig:repetive_repair_loops}
\end{figure}

Existing LLM-based RTL generation methods can be broadly divided into two lines of work. The first line follows a model-centric paradigm, which improves generation quality through domain-specific training or fine-tuning, as in CodeV-R1 \citep{zhu2026qimeng}, SiliconMind \citep{chen2026siliconmind}, and DeepRTL2 \citep{liu2025deeprtl2}. While effective, these methods often require large-scale high-quality RTL data, substantial computational resources, and costly retraining when adapting to new design settings. In contrast, the second line follows an agent-centric paradigm, where multiple LLM-based components iteratively coordinate planning, code generation, simulation feedback, and automated debugging, without requiring additional model training or fine-tuning. Recent systems such as VerilogCoder \citep{ho2025verilogcoder}, MAGE \citep{zhao2025mage}, and VeriAgent \citep{wang2026veriagent} demonstrate the potential of this direction. However, existing agent-centric approaches still face significant challenges in complex tasks that require long-horizon temporal reasoning and efficient iterative refinement, such as the RTLLM v2 benchmark \citep{liu2024openllm}.
We attribute these limitations to three connected issues in current
agent-centric RTL generation workflows. First, directly feeding raw verification
or waveform feedback to agents can easily lead to repetitive repair loops, as
shown in Figure~\ref{fig:repetive_repair_loops}. Second, RTL functional
debugging lacks structured semantic feedback for root-cause localization.
Waveform traces and mismatch tables show how signal values change over time,
but these observations do not directly point to the state transition, update
condition, or code region that first caused the downstream failure, especially
in sequential designs where the visible mismatch may appear many cycles after
the underlying design error. Third, current RTL generation workflows provide
limited support for managing debugging information across stages and iterations.
Most systems either discard such information after the current prompt, or store it mainly as reusable design rules, RTL design patterns, and optimization hints extracted from design reports. Functional debugging, however, produces
information with different lifetimes and scopes: the current waveform-debugging
state, failed repairs within the same task, and lessons distilled from
successful tasks should be reused in different ways. Without separating these
roles, agents may repeat ineffective repairs or carry case-specific details
into later decisions where they no longer apply.

To address these issues, we propose VeriMA, a memory-enhanced multi-agent
framework for RTL code generation. This paper makes the following contributions:
\begin{itemize}
    \item \textbf{Route-aware context orchestration.} VeriMA organizes RTL
    generation as a staged multi-agent workflow that decides which information
    source should be retrieved, which agent should receive it, and how the
    injected context should change across generation, refinement, verification,
    debugging, and reflection.

    \item \textbf{Structured evidence feedback.} We develop a dual-agent
    waveform debugging mechanism for structured evidence feedback. Instead of
    passing raw waveform mismatches directly to a repair agent, the diagnosis
    agent converts simulation failures into semantic debugging evidence,
    including the observed failure pattern, likely root cause, and affected RTL
    logic, while the repair agent performs targeted correction based on this
    evidence.

    \item \textbf{Scope-aware memory for iteration.} VeriMA uses scope-aware memory to separate loop-local, task-local, and cross-task information. It uses working memory to maintain the active state within the current waveform-debugging loop, and experiential memory to preserve task-local reflections and cross-task insights for later generation attempts.
\end{itemize}

Experiments show that VeriMA achieves a 99.4\% syntax pass rate and a 97.4\% functional pass rate on VerilogEval v2 \citep{pinckney2025revisiting}, and a 96.0\% syntax pass rate and an 88.0\% functional pass rate on RTLLM v2 \citep{liu2024openllm}, demonstrating strong performance across both benchmarks and improvements over existing baselines.

\section{Related Work}

\paragraph{Benchmarks and evaluation.} Standardized evaluation benchmarks have played a central role in advancing LLM-based RTL generation. VerilogEval \citep{liu2023verilogeval} established a functional-correctness-based benchmark for evaluating LLM-generated Verilog code on HDLBits-derived tasks. VerilogEval v2 \citep{pinckney2025revisiting} broadened this framework to specification-to-RTL generation while adding support for in-context learning and failure analysis. Complementing these efforts, RTLLM v2 \citep{liu2024openllm} targets more complex natural-language-to-RTL design tasks and evaluates generated designs across syntax correctness, functional correctness, and design quality. These benchmarks provide important foundations for measuring LLM-based RTL generation, and they also motivate subsequent work to improve generation quality beyond direct prompting.

\begin{figure*}[t]
  \centering
  \includegraphics[width=\textwidth]{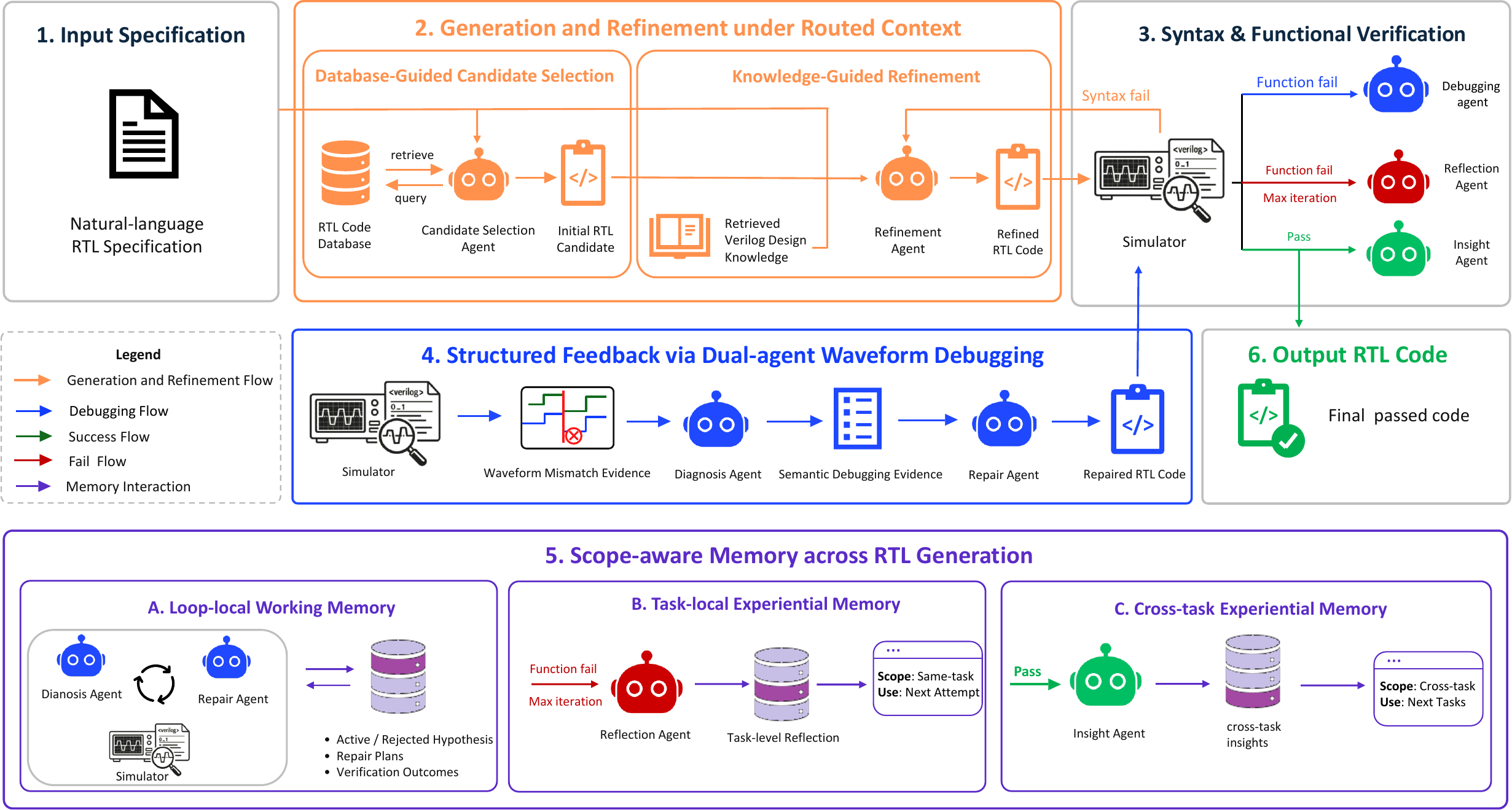}
  \caption{Overall architecture of VeriMA. Given an RTL specification, VeriMA retrieves a verified initial candidate from the RTL code database, refines it with Verilog design knowledge, and verifies the code through syntax checking and functional simulation. Syntactically valid but functionally incorrect designs are repaired through dual-agent waveform debugging. Reflections from failed attempts and insights from successful designs are stored in memory to guide later iterations and future design tasks.}
  \Description{A system architecture diagram showing candidate selection, knowledge-guided refinement, syntax and functional verification, dual-agent waveform debugging, and memory modules for reflections and insights.}
  \label{fig:overview}
\end{figure*}

\paragraph{Model adaptation and fine-tuning.} Another major research direction focuses on adapting LLMs to hardware design tasks through specialized training and fine-tuning. CodeV-R1 \citep{zhu2026qimeng} improved RTL generation through reasoning-enhanced training, while SiliconMind \citep{chen2026siliconmind} adopted domain-specific fine-tuning to better align LLMs with hardware design syntax and semantics. DeepRTL2 \citep{liu2025deeprtl2} further proposes a family of versatile LLMs that extend beyond Verilog code generation to support diverse RTL-stage tasks, including RTL understanding, code retrieval, equivalence checking, and performance prediction. Unlike these training-based methods, our work improves RTL generation through inference-time multi-agent reasoning rather than additional model fine-tuning.

\paragraph{Agent-centric frameworks.} Related efforts have explored adaptive context selection and routing, feedback-guided error correction, and persistent experience reuse in broader LLM-based systems \citep{guo2025optimizing,qian2025tackling,liu2025mobilesteward,wang2025toolsql,zhang2026afl,xu2026dream}. Within code generation, the success of LLM-based systems \citep{zhang2023self, qian2024chatdev, he2024cocost, islam2024mapcoder} has further motivated the development of inference-time agentic frameworks for Verilog generation, where
verification feedback is used to explore or repair candidate RTL implementations. EvolVE \citep{hsin2026evolve} applies evolutionary search, MAGE \citep{zhao2025mage} explores candidate implementations through multi-agent sampling, and VerilogCoder \citep{ho2025verilogcoder} uses AST-based waveform tracing for functional debugging. VeriAgent \citep{wang2026veriagent} further investigates evolving memory for Verilog code generation. In adjacent hardware-design automation, AnalogAgent \citep{bao2026analogagent} explores multi-agent analog circuit design with self-evolving memory, showing that execution feedback can be distilled into reusable design guidance. VeriMA differs by marrying dual-agent waveform debugging with memory-enhanced iteration and experience reuse. It separates waveform interpretation from code-level repair, maintains waveform debugging history, and reuses reflections and insights across attempts and tasks.

\section{Methodology}


The overall architecture of VeriMA is illustrated in Figure \ref{fig:overview}. VeriMA follows a route-aware context orchestration workflow, where different forms of context are used at different points in RTL generation. Given a natural language specification, VeriMA retrieves relevant RTL candidates and Verilog knowledge for generation and refinement. The generated code is then evaluated through syntax checking and functional simulation. If a syntax-valid design still fails functional simulation, the diagnosis agent converts waveform traces and mismatch tables into structured semantic evidence for root-cause localization. The repair agent then uses this evidence to make targeted RTL corrections. Verification outcomes are also stored through scope-aware memory, where working memory records the active debugging state and experiential memory preserves task-local reflections and cross-task insights to guide subsequent generation attempts.

\subsection{Generation and Refinement under Routed Context}
\label{sec:Generation and Refinement under Routed Context}




Given a natural language specification, the first stage of VeriMA aims to produce a syntax-valid RTL candidate before functional debugging. VeriMA first retrieves a verified RTL candidate as code-level context, then retrieves relevant Verilog design knowledge as refinement context, and finally routes syntax feedback back to the refinement agent when compilation errors remain.

\paragraph{Candidate context from RTL retrieval.}
Inspired by retrieval-based initialization strategies for code generation \citep{parvez2021retrieval, zhang2023repocoder, wang2025analogsage}, VeriMA retrieves an initial RTL candidate from a pre-built code database. The database is constructed from a subset of VerilogDB \citep{calzada2025verilogdb} that does not overlap with the evaluation tasks by task name, module name, or exact RTL code. Each design in the database is stored as a structured record containing its module name, functional description, port information, and Verilog implementation. The textual fields of each record are embedded for retrieval, and the Verilog implementation is returned as the candidate. Given a target specification, the candidate selection agent first rewrites it into a retrieval query that summarizes the required functionality and interface. VeriMA then embeds this query and retrieves the most similar record by cosine similarity. The retrieved RTL serves as an initialization rather than a final solution, providing structural and implementation context for the following refinement step.

\paragraph{Knowledge context for refinement.}
Because the retrieved candidate may not fully satisfy the target specification, the refinement agent adapts it using relevant Verilog design knowledge retrieved from an external knowledge base. This knowledge base is built offline from a Verilog design textbook \citep{readler2011verilog}, whose text is cleaned, divided into passages, and embedded for retrieval. During refinement, VeriMA forms a retrieval query from the target specification and the current candidate, and summarizes the retrieved passages before passing them to the refinement agent. With this knowledge, together with the specification and candidate code, the agent can revise the implementation while preserving the required module interface and behavior. The refined code is checked for syntax correctness before downstream functional simulation. If syntax errors remain, the compiler feedback is routed back to the refinement agent for another correction round.

\begin{figure*}[t]
  \centering
  \includegraphics[width=\textwidth]{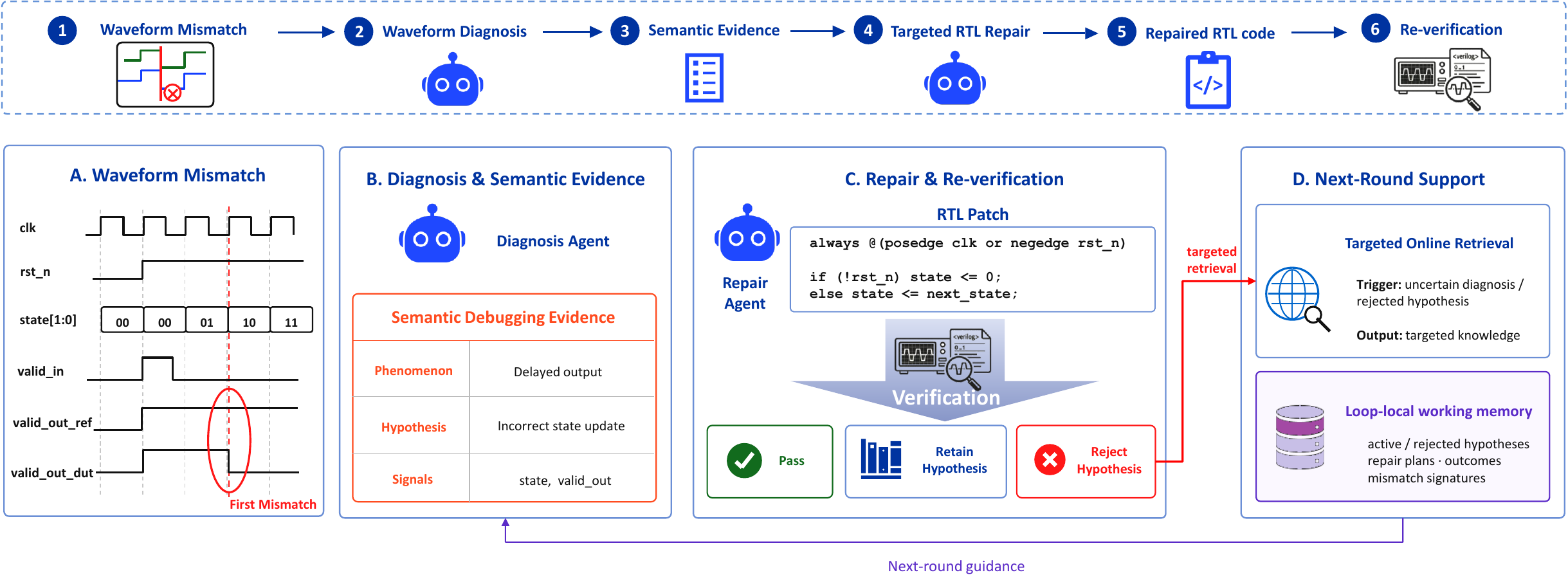}
  \caption{Dual-agent waveform debugging in VeriMA. Simulation logs, waveform traces, and mismatch tables are converted by the diagnosis agent into root-cause evidence, which the repair agent uses for targeted RTL correction and re-verification.}
  \Description{A workflow diagram for dual-agent waveform debugging, where mismatch traces are diagnosed semantically before a repair agent edits and reevaluates the RTL code.}
  \label{fig:wave_debugging}
\end{figure*}

\subsection{Structured Feedback via Dual-agent Waveform Debugging}

After generation and refinement, a syntax-valid RTL design can fail
functional simulation due to incorrect state updates, delayed outputs, or
missing control conditions. Simulation feedback is exposed through logs and
processed into waveform traces and mismatch tables. These observations show
where the generated behavior diverges from the expected behavior, but they do not directly identify the RTL logic that first caused the failure. This gap is
especially important for sequential designs, where the first visible mismatch
may occur several cycles after the underlying design error.

VeriMA therefore turns waveform-level observations into structured evidence
before code repair. As shown in Figure~\ref{fig:wave_debugging}, the diagnosis
agent first analyzes the mismatch information together with the current RTL
code, simulation log, verification contract, and relevant debugging state. It
summarizes the observed failure pattern, the likely root cause, the affected
signals or logic regions, and the expected repair direction. When the diagnosis
is uncertain, or when a previous repair fails to improve the mismatch behavior,
VeriMA retrieves targeted RTL debugging knowledge related to the suspected
failure mechanism and uses it to refine the diagnosis.

The repair agent receives the structured semantic evidence together with
the waveform trace, rather than raw waveform feedback alone. Based on this
evidence, it is instructed to apply a targeted RTL correction and avoid
unrelated code changes. The repaired design is evaluated again through
simulation. If the functional check passes, the debugging process terminates.
Otherwise, the new verification outcome is used to decide whether the current
hypothesis should be retained, revised, or rejected in the next round.
\subsection{Scope-aware Memory across RTL Generation}

Prior work has shown that feedback from previous attempts can guide later reasoning and repair \citep{zhang2023self, ma2025advancing, zhong2024debug}. VeriMA uses scope-aware memory to separate loop-local, task-local, and cross-task information. Loop-local information, such as the active hypothesis and recent verification outcomes, is kept in working memory for the current waveform-debugging loop. Task-local reflections and cross-task insights are stored as experiential memory, so they can guide later attempts without mixing short-lived debugging state with reusable design experience.

\paragraph{Loop-local working memory.}

During waveform debugging, VeriMA maintains a loop-local working memory for the diagnosis-repair process. It stores the current root-cause hypothesis, rejected hypotheses, affected signals or logic regions, repair directions, and the latest verification outcome. This state is useful because functional simulation shows how generated signals differ from the expected behavior over time, while the responsible RTL logic often has to be inferred from earlier transitions and update conditions.

After each repair, VeriMA compares the new failure signature with the previous one. An improving repair retains the current hypothesis; an unchanged or worse signature moves the hypothesis to the rejected set; a syntax-invalid patch triggers implementation repair without discarding the semantic diagnosis. In this way, waveform debugging follows the evidence from one repair round to the next instead of treating each code edit as an isolated attempt.

\paragraph{Task-local experiential memory.}

When an end-to-end generation attempt fails, the \textit{reflection agent} summarizes the dominant cause of failure and the recommended direction for the next attempt using the generation trajectory, syntax and functional logs, and verification feedback. These reflections form task-local experiential memory. They are reused only in later attempts of the same RTL task and are cleared when the framework moves to a new design. This scope helps the next attempt avoid the same faulty structure without carrying task-specific failure details into unrelated tasks.

\paragraph{Cross-task experiential memory.}

When a design passes both syntax and functional verification, the \textit{insight agent} abstracts a concise RTL design principle from the successful trajectory. These insights form cross-task experiential memory and are routed back as general guidance for later RTL generation tasks. Later prompts reuse only the textual insight, not the successful RTL code itself. They still center on the current task specification, while VeriMA accumulates verified RTL design experience over time.

\section{Experiments}
\label{Experiments}

\subsection{Experimental Settings}
\label{Experimental Settings}

\paragraph{Benchmarks.} We evaluate our method on two Verilog code generation benchmarks, VerilogEval v2 \citep{pinckney2025revisiting} and RTLLM v2 \citep{liu2024openllm}. For RTLLM v2, we additionally instrument the testbenches to print mismatch messages and generate waveforms for debugging. This instrumentation does not change the original functional checks or pass/fail criteria. For final scoring, we use the original testbench unchanged when it correctly validates the benchmark-provided golden design. For confirmed benchmark-side errors, we use a corrected testbench that preserves the intended functional criterion. The same evaluation protocol is applied to VeriMA and all reproduced baselines, and all affected tasks are listed in Appendix~\ref{app:rtllm2 correction}. We additionally use RealBench \citep{jin2025RealBench} to evaluate the applicability of the VeriMA Toolkit to more realistic RTL generation tasks. RealBench is constructed from open-source intellectual property (IP) designs in the real world. It contains larger modules with more detailed specifications, complex interfaces, and richer control and temporal behaviors. We evaluate the 60 module-level tasks using their textual specifications, with all benchmark images excluded. RealBench is used as an additional realistic-task evaluation of the toolkit, rather than as part of the main benchmark comparison.

\paragraph{Baselines.} We compare our method against two categories of baselines: fine-tuned RTL generation models, including DeepRTL2 \citep{liu2025deeprtl2}, SiliconMind \citep{chen2026siliconmind}, and CodeV-R1 \citep{zhu2026qimeng}; and agent-centric RTL generation frameworks, including VerilogCoder \citep{ho2025verilogcoder}, MAGE \citep{zhao2025mage}, and EvolVE \citep{hsin2026evolve}. For the agent-centric baselines, we follow the settings reported in their original papers and evaluate all methods with three LLM backbones: DeepSeek-V4-Flash, Claude-Sonnet-4.6 and GPT-4o-mini. For our framework, we use the default decoding settings of each model API without manually overriding temperature or top-p. Syntax and functional pass rates are adopted as the evaluation metrics.

\paragraph{VeriMA implementation.} \texttt{text-embedding-3-large} is used for embedding-based retrieval. The RAG knowledge base is built from \citep{readler2011verilog}, and the candidate RTL database is constructed without design-task overlap with the evaluation benchmarks. Each task is allowed up to three end-to-end attempts; syntax refinement and dual-agent waveform debugging are each limited to three iterations. For VerilogEval v2 and RTLLM v2, syntax and functional correctness are evaluated using the open-source Icarus Verilog simulator.\footnote{\url{https://github.com/steveicarus/iverilog}} For RealBench, we use the benchmark-provided task workspaces and verification scripts to perform syntax checking and functional simulation, and report syntax and functional pass rates over the 60 module-level tasks. 

\subsection{Experimental Results}

Table \ref{tab:main-results} summarizes the pass-rate results on VerilogEval v2 and RTLLM v2. The rows under ``Fine-tuned Models'' are included as reference results from prior papers and use their reported best pass@1 results. Since these methods may use different training data, backbones, and evaluation protocols, we mainly focus on the controlled comparisons within each reproduced backbone group.

\begin{table*}[t]
\caption{
Main comparison on VerilogEval v2 and RTLLM v2.
Syn. and Func. denote the final syntax and functional pass rates after each method’s complete generation process, respectively.
The $\Delta$Func (pp) columns report percentage-point changes in functional pass rate
over direct generation with the same backbone.
VerilogEval v2 contains 156 tasks, while RTLLM v2 contains 50 tasks.
Results for fine-tuned models are taken from the corresponding original
papers, with the best reported pass@1 result shown when multiple settings
are available.
Within each reproduced-backbone group, the best result in each metric column is
shown in \textbf{bold}, and the second-best result is \underline{underlined}.
}
\label{tab:main-results}

\centering
\small
\setlength{\tabcolsep}{3.5pt}
\renewcommand{\arraystretch}{1.05}

\begin{threeparttable}
\begin{tabular*}{\textwidth}{@{\extracolsep{\fill}}llcccccc@{}}
\toprule
\textbf{Model} &
\textbf{Method} &
\multicolumn{3}{c}{\textbf{VerilogEval v2}} &
\multicolumn{3}{c}{\textbf{RTLLM v2}} \\
\cmidrule{3-5}
\cmidrule{6-8}
&
&
\textbf{Syn. (\%)} &
\textbf{Func. (\%)} &
\textbf{$\Delta$Func (pp)} &
\textbf{Syn. (\%)} &
\textbf{Func. (\%)} &
\textbf{$\Delta$Func (pp)} \\
\midrule

\multirow{3}{*}{Fine-tuned Models}
& DeepRTL2
& -- & -- & -- & 71.6 & 43.7 & -- \\
& SiliconMind
& -- & 76.5 & -- & -- & 67.9 & -- \\
& CodeV-R1
& -- & 68.8 & -- & -- & 68.0 & -- \\
\cmidrule{1-8}

\multirow{5}{*}{DeepSeek-V4-Flash}
& Direct LLM
& 87.2 & 77.6 & -- & 62.0 & 44.0 & -- \\
& VerilogCoder
& 81.4 & 78.9 & +1.3 & 86.0 & 60.0 & +16.0 \\
& MAGE
& 86.5 & 78.8 & +1.2 & 82.0 & 42.0 & -2.0 \\
& EvolVE\tnote{*}
& \textbf{99.4} & \underline{91.7} & \underline{+14.1}
& \underline{88.0} & \underline{86.0} & \underline{+42.0} \\
& VeriMA
& \textbf{99.4} & \textbf{97.4} & \textbf{+19.8}
& \textbf{96.0} & \textbf{88.0} & \textbf{+44.0} \\
\cmidrule{1-8}

\multirow{4}{*}{Claude-Sonnet-4.6}
& Direct LLM
& 97.4 & 85.3 & -- & 86.0 & 62.0 & -- \\
& MAGE
& 86.5 & 80.8 & -4.5 & 76.0 & 40.0 & -22.0 \\
& EvolVE\tnote{*}
& \underline{98.7} & \underline{91.7} & \underline{+6.4}
& \underline{92.0} & \underline{86.0} & \underline{+24.0} \\
& VeriMA
& \textbf{100.0} & \textbf{98.1} & \textbf{+12.8}
& \textbf{98.0} & \textbf{90.0} & \textbf{+28.0} \\
\cmidrule{1-8}

\multirow{5}{*}{GPT-4o-mini}
& Direct LLM
& 94.9 & 53.8 & -- & \underline{82.0} & 50.0 & -- \\
& VerilogCoder
& \underline{97.4} & \underline{62.8} & \underline{+9.0}
& 76.0 & 40.0 & -10.0 \\
& MAGE
& 93.6 & 56.4 & +2.6 & 62.0 & 26.0 & -24.0 \\
& EvolVE\tnote{*}
& 95.5 & 59.0 & +5.2 & 56.0 & \underline{56.0} & \underline{+6.0} \\
& VeriMA
& \textbf{99.4} & \textbf{68.6} & \textbf{+14.8}
& \textbf{86.0} & \textbf{60.0} & \textbf{+10.0} \\

\bottomrule
\end{tabular*}

\begin{tablenotes}[flushleft]
\footnotesize
\item[*]
EvolVE is a sample-and-search-based method.
For a fair comparison, we report its results using 15 sampled nodes.
A dash (--) indicates that the corresponding result is unavailable or not applicable.
Token consumption of all methods is reported in Appendix~\ref{app:cost}.
\end{tablenotes}
\end{threeparttable}
\end{table*}


Using DeepSeek-V4-Flash as the main backbone, VeriMA achieves the highest functional
pass rate on both VerilogEval v2 and RTLLM v2. The $\Delta$Func columns show
that the gains are especially large on RTLLM v2, where tasks require more
temporal reasoning and functional debugging. VeriMA
improves functional pass rate by 19.8 percentage points on VerilogEval v2 and
44.0 percentage points on RTLLM v2 over direct generation, while also surpassing
the other reproduced agent-centric methods in functional correctness. These
results suggest that structured waveform diagnosis and memory-guided repair
provide benefits beyond general multi-agent collaboration or candidate-space
search alone.

\begin{figure}[t]  
  \centering  
  \includegraphics[width=0.45 \textwidth]{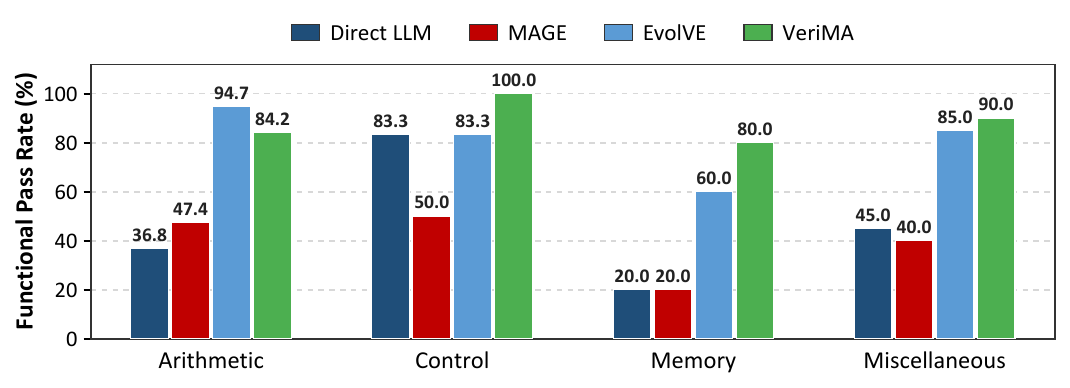}
  \caption{Functional pass rate by RTLLM v2 category.}
  \Description{A bar chart comparing functional pass rates across RTLLM v2 design categories for different methods.}
  \label{fig:category result}
\end{figure}

Figure \ref{fig:category result} breaks down the DeepSeek-V4-Flash results on RTLLM v2 by design category. VeriMA performs best in Control, Memory, and Miscellaneous tasks, while EvolVE leads on Arithmetic. These results suggest that structured evidence feedback is particularly useful for tasks involving state updates, temporal behavior, and control-dependent
operations, where raw mismatch counts do not directly reveal the repair location.
Arithmetic tasks show a different pattern and may benefit more from broader
candidate exploration. VeriMA shows stronger advantages when waveform feedback
can be converted into root-cause evidence for targeted repair.

Beyond the main DeepSeek-V4-Flash setting, we evaluate VeriMA on Claude-Sonnet-4.6 and GPT-4o-mini to examine its generalization across backbones with different coding capabilities. The same trend holds in both settings. With the stronger Claude-Sonnet-4.6 backbone, VeriMA raises functional pass rate from 85.3\% to 98.1\% on VerilogEval v2 and from 62.0\% to 90.0\% on RTLLM v2. The stronger model can better use the structured evidence produced by the diagnosis agent and translate the localized root cause into effective RTL repairs.

\begin{table*}[t]
\caption{
Ablation results on RTLLM v2. Token Cost denotes total token consumption. Debug Fix Ratio is computed over tasks that triggered wave debugging. Avg. Debug Iter is computed from the total wave-debug iteration count divided by the number of triggered wave-debug tasks. Avg. Fix Iter is computed over wave-debugged tasks that were eventually fixed. Results are from a single run. Repeated-run results with additional controls are reported in Appendix~\ref{app:ablation}.
}
\label{tab:ablation-results}

\centering
\small
\setlength{\tabcolsep}{3.5pt}
\renewcommand{\arraystretch}{0.95}

\begin{tabular}{lccccc}
\toprule
\textbf{Metric} & \textbf{Baseline} & \textbf{w/o Knowledge} & \textbf{Wave Single Agent} & \textbf{w/o Wave Memory} & \textbf{w/o All Memory} \\
\midrule
Syntax Success        & 48/50 & 47/50 & 46/50 & 43/50 & 46/50 \\
Functional Success      & 44/50 & 42/50 & 42/50 & 42/50 & 42/50 \\
Token Cost            & 3.40M & 2.34M & 4.98M & 4.61M & 3.97M \\
Debug Fix Ratio       & 10/14 (71.4\%) & 6/11 (54.5\%) & 8/12 (66.7\%) & 11/12 (91.7\%) & 11/15 (73.3\%) \\
Avg. Debug Iter       & 3.64 & 5.45 & 4.75 & 2.75 & 3.40 \\
Avg. Fix Iter         & 1.50 & 2.50 & 2.63 & 2.18 & 1.27 \\
\bottomrule
\end{tabular}
\end{table*}

The GPT-4o-mini results show that VeriMA can also benefit weaker backbones, although the final performance is still limited by the model capability. On VerilogEval v2, VeriMA improves functional pass rate from 53.8\% to 68.6\%, outperforming MAGE, VerilogCoder, and EvolVE by 17.8\%, 8.5\%, and 14.0\%, respectively. On RTLLM v2, VeriMA improves functional pass rate from 50.0\% to 60.0\%, also outperforming MAGE and EvolVE. These results suggest that the proposed framework provides useful structure even for weaker models. However, the lower absolute performance compared with stronger backbones also shows that VeriMA does not eliminate the need for model capability; instead, it helps different backbones better exploit simulation feedback, with stronger models benefiting more from the structured diagnosis-and-repair process.

\subsection{Ablation Study}
\label{sec:ablation}


Table~\ref{tab:ablation-results} evaluates how knowledge retrieval,
dual-agent waveform debugging, and memory contribute to VeriMA on RTLLM v2.


\textbf{Knowledge retrieval and dual-agent debugging both matter for reliable
repair.} Removing knowledge or replacing dual-agent waveform debugging with
\textit{Wave Single Agent} reduces functional success and increases debugging
effort. \textit{Wave Single Agent} is especially costly, consuming the most
tokens and requiring more iterations for fixed tasks. This supports the design choice of separating structured evidence feedback from RTL repair. The diagnosis agent first turns verification feedback into a usable root-cause hypothesis, which gives the repair agent a clearer basis for RTL edits.


\textbf{Waveform memory stabilizes the loop-local debugging process.} Removing
waveform memory lowers overall syntax and functional success and increases token
cost, even though its debug fix ratio appears higher. This higher ratio should
be read together with the larger repair effort. Without loop-local memory,
successful repairs require more iterations and the generation-debugging process
becomes less stable.


\textbf{Scope-aware memory improves repair coverage on harder tasks.} Removing
all memory components produces a lower average fix iteration, but this mainly
reflects a survivor effect. Easier tasks can still be repaired quickly, while
harder cases lose the debugging history, task-level reflections, and reusable
insights needed to recover. For example, \texttt{serial2parallel} is repaired by
the full system but fails after exhausting 9 wave-debug iterations in
\textit{w/o All Memory}. This supports separating loop-local, task-local, and
cross-task memory rather than treating all debugging experience as one shared
context.


Since VeriMA reuses insights across tasks, we also test whether task order affects performance. Across original, reversed, and randomly shuffled VerilogEval v2 orders, both syntax and functional pass rates vary by at most 0.6 percentage points. This suggests that cross-task experiential memory provides reusable guidance without making the framework depend on a particular task sequence. The reused insights therefore behave as general guidance rather than order-specific artifacts.

\begin{table}[t]
    \centering
    \caption{Task-order robustness on VerilogEval v2.}
    \label{tab:verilogeval2_order}
    \begin{tabular}{lcc}
        \toprule
        \textbf{Task Order} & \textbf{Syntax Pass (\%)} & \textbf{Functional Pass (\%)} \\
        \midrule
        Original & 99.4 & 97.4 \\
        Reverse  & 99.4  & 96.8  \\
        Random   & 100.0 & 97.4  \\
        \bottomrule
    \end{tabular}
\end{table}

\subsection{Case Study}

\begin{figure*}[t]
  \centering
  \includegraphics[width=\textwidth]{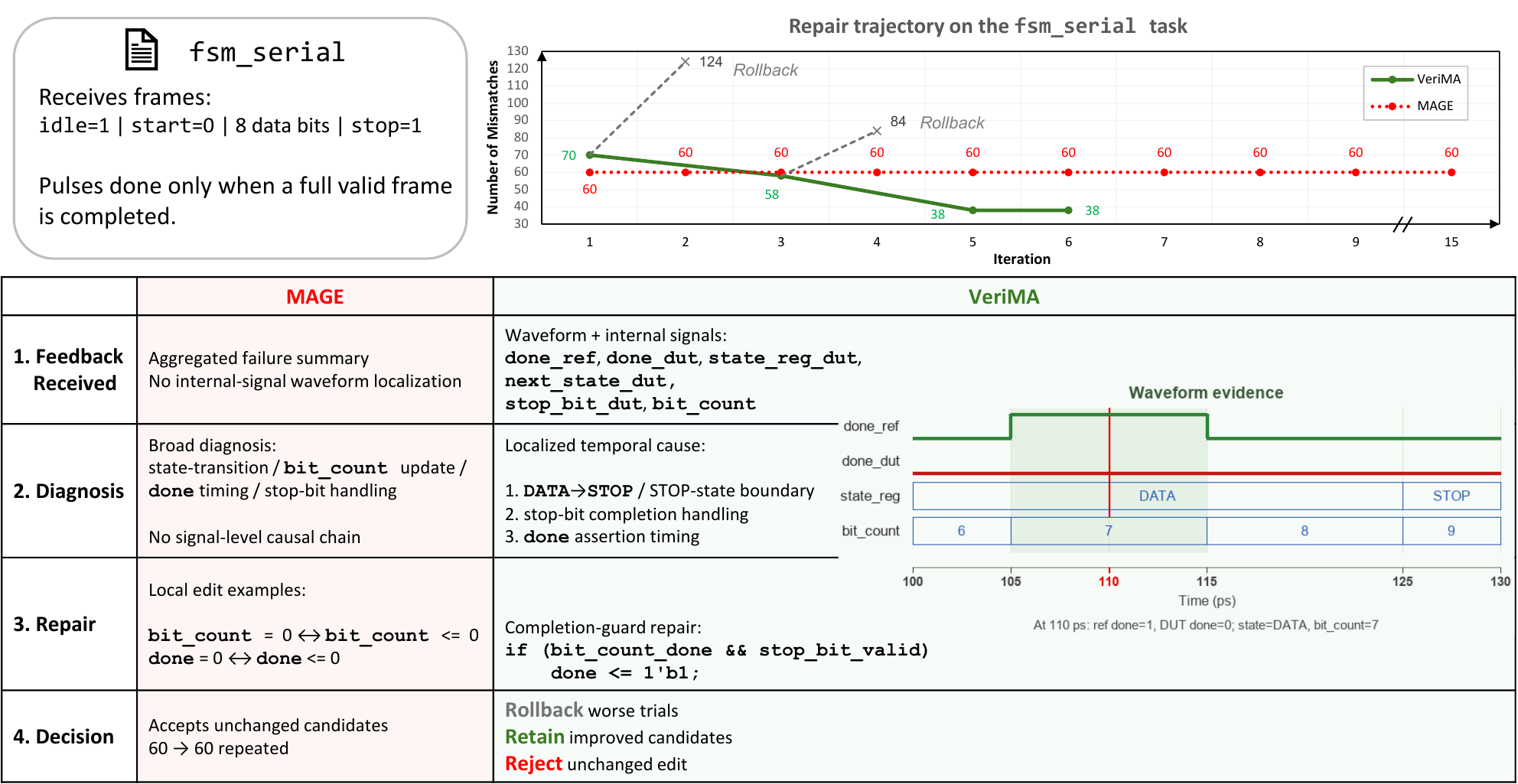}
  \caption{Case study on \texttt{fsm\_serial}. VeriMA rejects worse trial patches ($70\rightarrow124$, $58\rightarrow84$) and retains improving repairs ($70\rightarrow58\rightarrow38$), while MAGE remains at 60 mismatches. The waveform inset shows the key evidence at 110 ps: \texttt{done\_ref} = 1 while \texttt{done\_dut} = 0, with the generated design still in \texttt{DATA} at \texttt{bit\_count} = 7.}
  \Description{A case-study figure comparing VeriMA and MAGE on the fsm_serial task, showing mismatch-count changes across repair attempts and waveform evidence for the done-signal timing error.}
  \label{fig:fsm_serial_case_study}
\end{figure*}

We use the sequential \texttt{fsm\_serial} task as the main case study because it exposes a failure mode that is difficult to resolve through direct local RTL editing alone. The design must recognize a valid serial frame with an idle level, start bit, eight data bits, and stop bit, and assert \texttt{done} only
after the frame is complete. This requires the repair process to reason about state transitions, byte-completion timing, stop-bit validation, and the temporal alignment of \texttt{done}.

Figure~\ref{fig:fsm_serial_case_study} shows how the same failing task leads to different feedback-to-repair behaviors. MAGE receives aggregated simulation feedback and identifies broad error directions involving state transitions, \texttt{bit\_count}, \texttt{done}, and stop-bit handling. However, this feedback does not form a signal-level causal chain from the first divergent behavior to a specific repair condition. As a result, the RTL editor repeatedly applies local assignment-form edits and carries forward candidates that do not reduce the
mismatch count. The resulting trajectory shows how structured evidence feedback and scope-aware memory work together. The former makes the repair hypothesis more specific, and the latter prevents worse or unchanged edits from being carried forward.

We also revisit the \texttt{kmap1} task from
Figure~\ref{fig:repetive_repair_loops} as a complementary combinational case. Figure~\ref{fig:repetive_repair_loops} shows that, without debugging-history tracking, an agent can repeatedly return to the same ineffective repairs under similar waveform feedback. The detailed \texttt{kmap1} trajectory in Appendix~\ref{app:agent_debugging_case} shows the corresponding behavior under VeriMA. Structured evidence and memory preserve useful corrections and guide the agent toward distinct targeted repairs rather than cycling across debugging rounds.

\subsection{VeriMA Toolkit for Realistic RTL Generation}

To support reproducible evaluation and make VeriMA easier to use beyond our experimental setup, we organize its implementation as the VeriMA Toolkit.\footnote{Code and prompts are available at \url{https://github.com/yuxinzhao439-afk/verima-toolkit}.} The toolkit modularizes benchmark loaders, evaluator backends, agent wrappers, trace logging, and memory stores while preserving VeriMA’s agent roles and core generation, refinement, dual-agent waveform debugging, and memory workflow. It additionally introduces a state-preserving retry policy that enforces candidate compatibility, retains the best evaluated RTL, rolls back degraded repairs, and starts refinement from the best syntax-valid candidate rather than the latest attempt. We include RealBench as an additional module-level use case because it places the toolkit in a more practical execution setting, where each task has its own verification assets, interface constraints, and benchmark-specific build and simulation workflow. 

Appendix~\ref{app:toolkit} details the toolkit architecture and its integration with RealBench, and reports additional results obtained without the default verification contract derived from reference asset interfaces. For RealBench, benchmark-specific task interfaces and verification scripts are connected to the same generation, refinement, and dual-agent waveform debugging workflow used in the main evaluation.

Table~\ref{tab:RealBench_toolkit} reports the RealBench results under direct generation, VeriMA, and the VeriMA Toolkit. On DeepSeek-V4-Flash, VeriMA improves both syntax and functional success over direct generation, and the RealBench-oriented toolkit gives the best result in both metrics, raising functional success from 10.0\% to 31.7\%. This suggests that isolated evaluation, structured traces, and verification-feedback routing make the generation workflow more robust in realistic task environments. The same trend holds for Claude-Sonnet-4.6. Although direct generation is already stronger with this backbone, the VeriMA Toolkit still achieves the highest syntax and functional pass rates. The gains are therefore not limited to a weaker model. They also help a stronger model make better use of RealBench verification feedback. Compared with the reported RealBench baselines using DeepSeek-R1-671B and GPT-4o, the toolkit also remains substantially stronger, showing that the core VeriMA workflow can transfer to larger and more realistic RTL generation tasks.

\begin{table}[t]
\caption{Performance comparison on RealBench.}
\label{tab:RealBench_toolkit}

\centering
\small
\setlength{\tabcolsep}{3.5pt}
\renewcommand{\arraystretch}{1.08}

\begin{tabular}{llcc}
\toprule
\textbf{Model}
& \textbf{Method}
& \makecell{\textbf{Syntax(\%)}}
& \makecell{\textbf{Functional(\%)}} \\
\midrule

\makecell[l]{DeepSeek-R1-671B}
& RealBench
& 13.4
& 8.0 \\

\addlinespace[3pt]

GPT-4o
& RealBench
& 24.5
& 10.9 \\
\cmidrule(lr){1-4}

\multirow{3}{*}{\makecell[l]{DeepSeek-V4-Flash}}
& Direct LLM     & 25.0 & 10.0 \\
& VeriMA         & 65.0 & 28.3 \\
& VeriMA Toolkit & \textbf{83.3} & \textbf{31.7} \\
\cmidrule(lr){1-4}

\multirow{3}{*}{\makecell[l]{Claude-Sonnet-4.6}}
& Direct LLM     & 63.3 & 23.3 \\
& VeriMA         & 75.0 & 33.3 \\
& VeriMA Toolkit & \textbf{85.0} & \textbf{41.7} \\

\bottomrule
\end{tabular}
\end{table}

\section{Conclusion}


In this paper, we presented VeriMA, a memory-enhanced multi-agent framework for RTL code generation that integrates route-aware context orchestration, structured evidence feedback, and scope-aware memory for iteration. Through route-aware context orchestration, VeriMA coordinates which information sources are retrieved, which agents receive them, and how context is adapted across generation, refinement, verification, debugging, and reflection. Through structured evidence feedback, VeriMA converts waveform mismatches into semantic debugging evidence for targeted RTL correction. Through scope-aware memory, VeriMA separates loop-local, task-local, and cross-task information to reduce repetitive ineffective repairs and reuse successful debugging experience. VeriMA achieves 97.4\% and 88.0\% functional pass rates on VerilogEval v2 and RTLLM v2, respectively, demonstrating its effectiveness for reliable LLM-based RTL code generation. We further organize the implementation as the VeriMA Toolkit, which connects the reusable VeriMA core with benchmark-specific loading, evaluation, logging, and memory interfaces, and demonstrates its applicability on more realistic RealBench tasks.

\begin{acks}
This research is supported by the National Research Foundation, Singapore under the AI Singapore Programme (AISG Award No: AISG3-RPGV-2025-017).
\end{acks}

\section*{Limitations and Ethical Considerations}




There are two main limitations of this work. First, although our evaluation includes more realistic RTL generation tasks, existing benchmarks still fall short of fully capturing industrial hardware development scenarios. Second, our current evaluation mainly focuses on syntax and functional correctness, while Power, Performance, and Area (PPA) metrics remain underexplored. Future work should therefore extend agentic RTL generation toward more project-scale and physically informed design settings. One direction is to evaluate and improve multi-agent frameworks on larger hierarchical RTL projects with richer verification environments and more realistic design constraints. Another important direction is to incorporate PPA-aware feedback into the iterative generation and repair process, enabling agents to jointly reason about functional correctness and hardware efficiency. Finally, inspired by recent LLM-based world modeling in other decision-making domains [27], we plan to investigate world models of hardware behavior to further improve the quality and efficiency of chip design.

Our experiments use publicly available benchmarks and do not involve
human participants, personal data, or sensitive user information. We do
not identify direct fairness concerns involving protected demographic
groups.

\section*{Generative AI Usage}

Generative AI models are an integral component of the proposed VeriMA
framework. During the experiments, the language models specified in
Section~\ref{Experimental Settings} were used to generate, refine,
diagnose, and repair Verilog code according to the workflow described in
this paper. All model-generated RTL was evaluated using the benchmark
verification environments, and the reported results were obtained from
these automated evaluations. Generative AI tools were also used to assist with language polishing.

\bibliographystyle{ACM-Reference-Format}
\bibliography{custom}

\appendix

\renewcommand{\dbltopfraction}{0.9}

\begin{figure*}[t]
\centering
\includegraphics[width=0.70\textwidth]{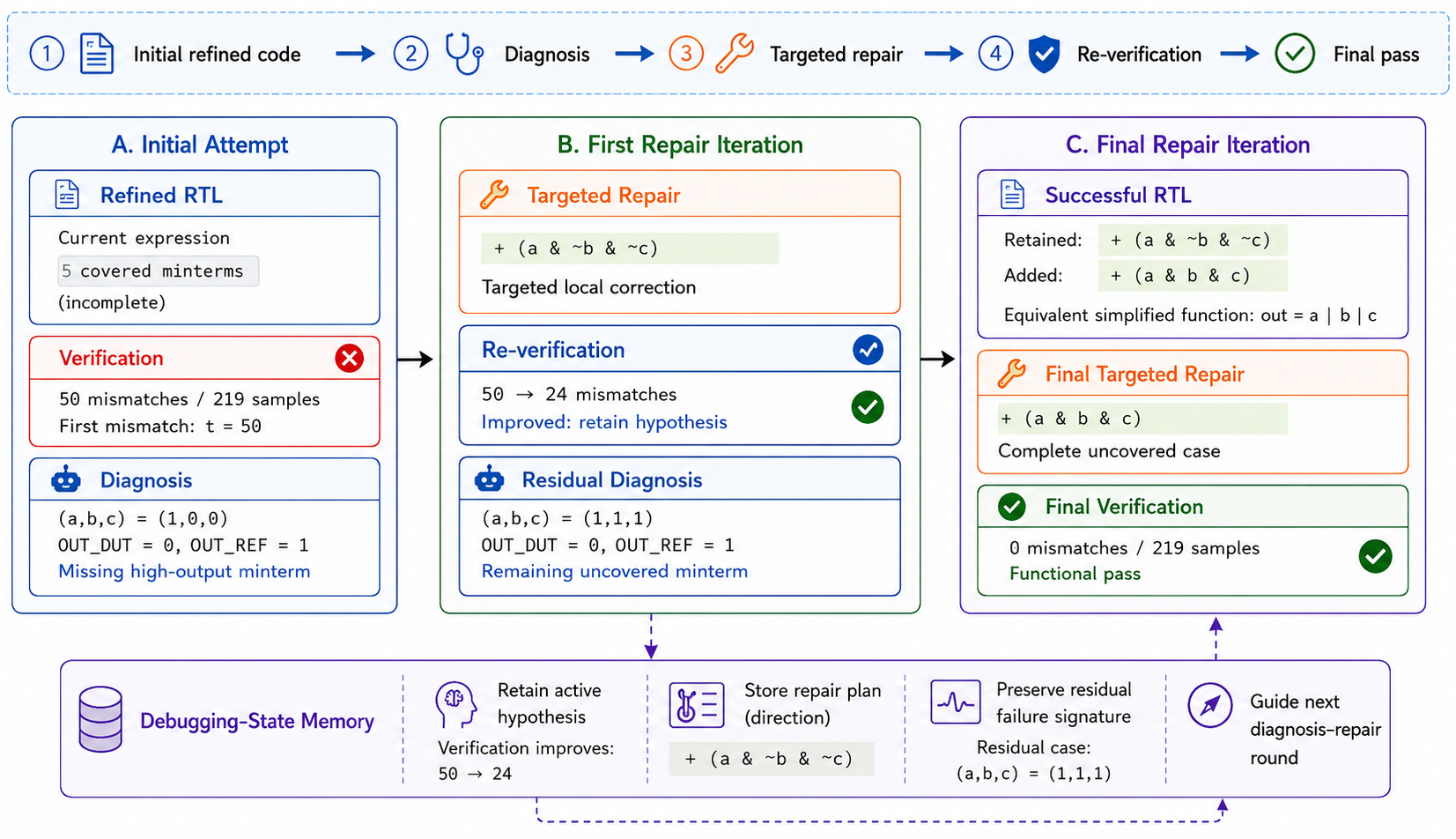}
\caption{Detailed VeriMA debugging trajectory on \texttt{kmap1}. The case complements the repetitive-repair failure in Figure~\ref{fig:repetive_repair_loops}: waveform mismatches are converted into semantic evidence about missing high-output conditions, and debugging history preserves effective Boolean-expression repairs for subsequent refinement.}
\Description{A case-study diagram showing how VeriMA converts waveform mismatches on kmap1 into targeted Boolean-expression repairs while retaining useful debugging history.}
\label{fig:kmap1_case_study}

\vspace{2pt}
\includegraphics[width=0.70\textwidth]{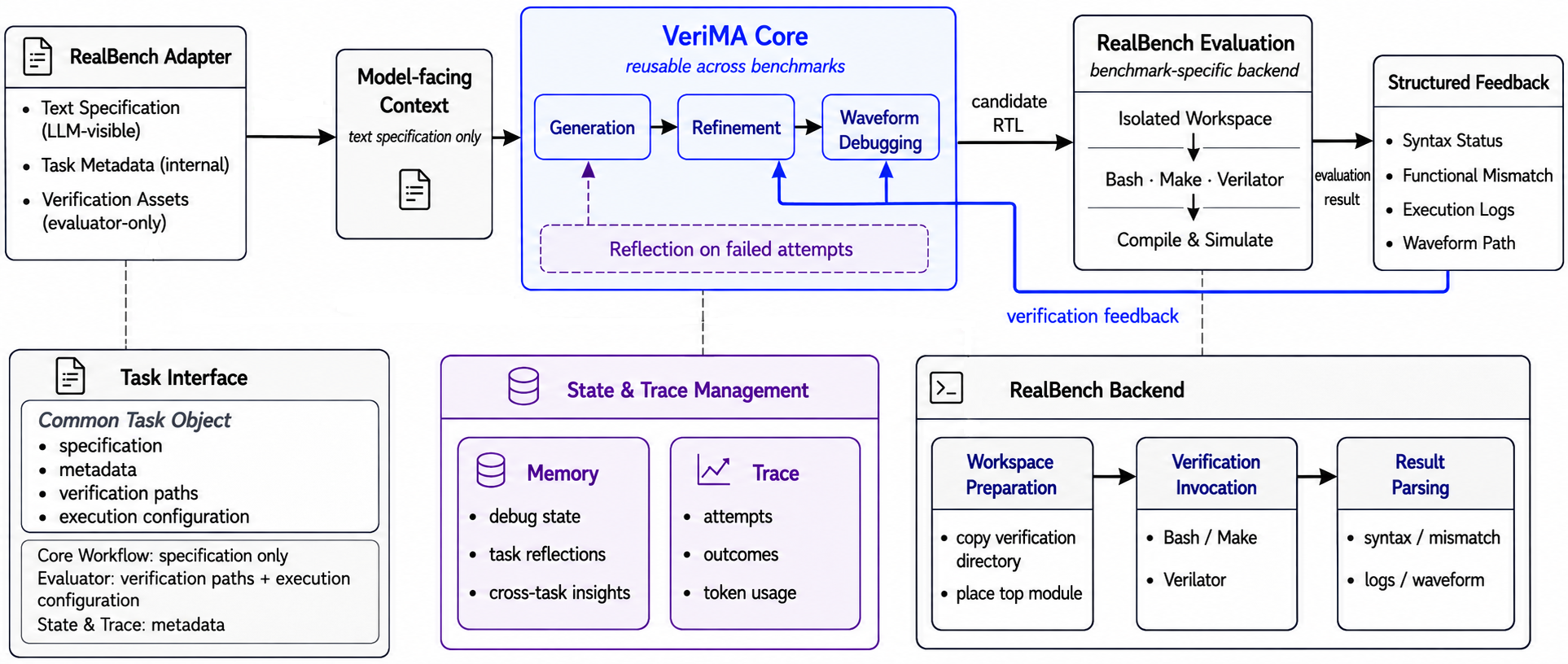}
\caption{Architecture of the VeriMA Toolkit and its integration with RealBench. With the verification contract disabled, only the textual specification is routed to the VeriMA agents and verification assets remain evaluator-only. Structured verification results are returned to the core for iterative refinement and waveform debugging.}
\Description{The figure shows a RealBench adapter, a common task object, the reusable VeriMA core, and a RealBench evaluation backend. Verification results are returned to the core, while lower panels summarize the task interface, memory and trace management, and backend execution.}
\label{fig:toolkit}
\end{figure*}

\section{Additional Experimental Analysis}
\label{app:additional}

\subsection{Repeated-Run Ablation}
\label{app:ablation}

To assess the stability of the ablation results in Section~\ref{sec:ablation}, we repeat each setting on RTLLM v2 over three independent runs with DeepSeek-V4-Flash. All runs use temperature 1.0, top-p 1.0, and a maximum output length of 32,768 tokens, which gives 150 task-runs per setting. In addition to the settings in Table~\ref{tab:ablation-results}, we add three controls that isolate individual components. w/o Semantic Evidence
keeps the diagnosis agent and the repair agent, together with the raw waveform trace and mismatch input, but does not pass the structured semantic evidence to the repair agent. w/o Insight disables only cross-task experiential memory, and
w/o Reflection disables only task-local experiential memory.

Table~\ref{tab:ablation-3run} reports the results. Recovery counts the
task-runs that entered waveform debugging and then passed functional
simulation, out of all 150 task-runs.

\begin{table}[H]
\caption{Repeated-run ablation on RTLLM v2 (DeepSeek-V4-Flash, three runs,
150 task-runs per setting). Func.\ is the mean $\pm$ sample SD of successful
tasks out of 50.}
\label{tab:ablation-3run}
\small
\begin{tabular}{lcc}
\toprule
Setting & Func.\ (/50) & Recovery (/150) \\
\midrule
Full                  & \textbf{44.00$\pm$1.73} & \textbf{40 (26.7\%)} \\
w/o Knowledge         & 43.33$\pm$3.06 & 31 (20.7\%) \\
Wave Single Agent     & 43.67$\pm$2.08 & 32 (21.3\%) \\
w/o Semantic Evidence & 43.33$\pm$2.08 & 35 (23.3\%) \\
w/o Insight           & 43.33$\pm$1.53 & 33 (22.0\%) \\
w/o Reflection        & 43.00$\pm$3.46 & 33 (22.0\%) \\
w/o Wave Memory       & 42.00$\pm$1.73 & 29 (19.3\%) \\
w/o All Memory        & 41.00$\pm$2.00 & 18 (12.0\%) \\
\bottomrule
\end{tabular}
\end{table}

The full system achieves the highest mean functional success and the largest
number of recovered task-runs. Differences in final functional success are
small for several settings, but recovery separates them more clearly. With the
two agents held fixed, removing structured semantic evidence lowers recovery
from 40 to 35 task-runs. Removing any single memory scope also reduces
recovery, and removing all three causes the largest decline, from 40 to 18
recovered task-runs. This indicates that the three memory scopes contribute
cumulatively to debugging recovery.

\subsection{Computational Cost}
\label{app:cost}

Table~\ref{tab:tokens} reports the total token consumption of each method on
each benchmark. 

\begin{table}[t]
\caption{Total token consumption (millions) with DeepSeek-V4-Flash.}
\label{tab:tokens}
\small
\begin{tabular}{lccc}
\toprule
Method & VerilogEval v2 & RTLLM v2 & RealBench \\
\midrule
Direct LLM     & 0.4  & 0.1  & 1.0 \\
VerilogCoder   & 85.1 & 50.3 & --  \\
MAGE           & 2.8  & 0.7  & --  \\
EvolVE         & 2.5  & 1.3  & --  \\
VeriMA         & 7.6  & 3.4  & 35.5 \\
VeriMA Toolkit & --   & --   & 29.1 \\
\bottomrule
\end{tabular}
\end{table}

Generation budgets are not directly comparable across methods. EvolVE evaluates
15 sampled nodes, and MAGE generates up to 20 RTL candidates per task. VeriMA
makes at most 21 code-producing calls per task across generation, refinement,
and repair. Its additional token use therefore comes mainly from multi-stage
diagnosis and repair rather than broader sampling. VeriMA stays within the same
order of magnitude as MAGE and EvolVE and well below VerilogCoder, while
achieving the highest functional pass rate on both VerilogEval v2 and RTLLM v2.
On RealBench, the VeriMA Toolkit uses 18.0\% fewer tokens than VeriMA.

\section{Additional Analysis of Dual-Agent Waveform Debugging}
\label{app:agent_debugging_case}

Figure~\ref{fig:kmap1_case_study} provides the detailed debugging trajectory of VeriMA on VerilogEval v2 Prob050 \texttt{kmap1}. This case complements Figure~\ref{fig:repetive_repair_loops}, where an agent repeatedly revisits ineffective repairs under similar waveform feedback. In contrast, the \texttt{kmap1} trajectory shows how VeriMA uses structured evidence and debugging history to move away from repeated local edits.

In this task, the initial implementation misses several input combinations that should produce a high output. The diagnosis agent converts waveform mismatches into semantic evidence about the uncovered high-output cases, and the repair agent adds the corresponding Boolean-expression terms. After an effective repair is retained, the remaining mismatches are analyzed again rather than returning to the same failed patch.

\section{VeriMA Toolkit Architecture and RealBench Integration}
\label{app:toolkit}

Figure~\ref{fig:toolkit} provides the detailed architecture of the VeriMA Toolkit and its integration with RealBench. For RealBench, the loader stores the textual specification and benchmark execution metadata in a common task object. Verification paths, build scripts, and reference assets are consumed by the evaluator backend, which prepares an isolated workspace, inserts the generated RTL implementation, and invokes the original benchmark verification flow. The resulting syntax status, functional mismatch information, execution logs, and waveform paths are returned as structured
feedback for refinement, dual-agent waveform debugging, and scope-aware memory updates.

In the default setting used for Table~\ref{tab:RealBench_toolkit}, the toolkit also applies a strict verification contract. It extracts header files, macros, and module interfaces from the verification assets and reference RTL and adds them to the generation prompt, without exposing the reference
implementation or testbench behavior. In 45 of the 60 tasks, every extracted structural identifier already appears in the specification. To exclude all reference-derived information from the prompt, we rerun the 60 tasks with DeepSeek-V4-Flash and the contract disabled. This run achieves 81.7\% syntax success (49/60) and 35.0\% functional success (21/60), compared with 83.3\% and 31.7\% under the default contract. The functional gain of the toolkit therefore
does not rely on reference-derived interface information.

\section{RTLLM v2 Instrumentation and Evaluation Protocol}
\label{app:rtllm2 correction}

We extend the RTLLM v2 testbenches with VCD generation,
mismatch counts, and first-mismatch timestamps for waveform debugging. These additions do not alter the functional pass/fail criteria.

For final scoring, we retain the original self-checking criterion
for tasks whose testbenches correctly validate the benchmark-provided
golden design. Benchmark-side corrections are applied only when an
issue is confirmed using the golden design. The same task-specific
evaluator is used for VeriMA and all reproduced baselines.

The following benchmark-side issues were corrected:
{\small\setlength{\leftmargini}{1.2em}
\begin{itemize}
    \setlength{\itemsep}{0pt}
    \setlength{\parskip}{0pt}
    \setlength{\parsep}{0pt}
    \setlength{\topsep}{2pt}

    \item \texttt{parallel2serial}, \texttt{freq\_divbyeven}: corrected
    the instantiated module name to match the specification.

    \item \texttt{fixed\_point\_adder}: replaced invalid random stimulus and corrected the testbench oracle.

    \item \texttt{fixed\_point\_substractor}: corrected the stimulus and oracle, and aligned the testbench name with the runner.

    \item \texttt{clkgenerator}: corrected reset initialization and
    checking to match the golden design's initial clock phase.

    \item \texttt{radix2\_div}: corrected request driving, result
    sampling, and the \texttt{res\_ready} handshake.

    \item \texttt{ring\_counter}: fixed array initialization and checking,
    and removed an unconditional pass.

    \item \texttt{asyn\_fifo}: rewrote the unsupported \texttt{break}-based reset, stimulus, and checking flow.
\end{itemize}}

\end{document}